\documentclass[
reprint,
superscriptaddress,
notitlepage,
 amsmath,amssymb,
 aps,
pra,
floatfix,
bibliography,
english
]{revtex4-2}
\UseRawInputEncoding

\usepackage[english]{babel}

\usepackage{lipsum}
\usepackage{color}
\usepackage{ragged2e}
\usepackage{afterpage}

\usepackage{array}
\usepackage{tabularx}
\usepackage{dcolumn}

\newcolumntype{C}[1]{>{\centering\arraybackslash}m{#1}}

\usepackage{enumitem}

\usepackage{amsmath,amssymb}
\usepackage[dvipsnames]{xcolor}

\usepackage[ruled,vlined,linesnumbered]{algorithm2e}

\SetKw{KwInParallel}{in parallel}
\usepackage{titlesec}

\titlespacing*{\section}
{0pt}{0.25cm}{0.25cm}

\titleformat*{\subsection}{\bf}{\raggedright}
\titlespacing*{\subsection}
{0cm}{0.25cm}{0cm}

\titleformat*{\subsubsection}{\it}{\raggedright}
\titlespacing*{\subsubsection}
{0cm}{0.5cm}{0.25cm}

\usepackage[paperwidth=210mm,paperheight=297mm,centering,hmargin=1.75cm,vmargin=2cm]{geometry}

\usepackage{eqnarray}

\usepackage{graphicx}% Include figure files

\newcommand\asm[1]{}

\usepackage{setspace}

\setcitestyle{super}

\begin{document}

%\title{Decentralized cooperative transport in a complex environment using physical interactions}

\title{A mazing swarm transports a payload to target using embodied and decentralized interactions}

\author{Eduardo Calvo}
%\affiliation{School of Physics and Astronomy, and the Center for Physics and Chemistry of Living Systems, Tel Aviv University, Tel Aviv 6997801, Israel}

\author{Luco Buise}
%\email[]{matanbz@gmail.com}

\author{Matan Yah Ben Zion}
\email[]{matanbz@gmail.com}

%\affiliation{School of Physics and Astronomy, and the Center for Physics and Chemistry of Living Systems, Tel Aviv University, Tel Aviv 6997801, Israel}

\affiliation{Department of Artificial Intelligence, Donders Center for Cognition, Radboud University, Nijmegen, Netherlands}

\begin{abstract}

Cooperative transport in complex environments prevails in ants, but remains difficult to implement in robotic swarms. Here we propose a decentralized approach where a swarm cooperatively transports a payload to a target in a complex maze. We show that combining mechanical interactions embodied in the robots' physical design with a distributed information-relaying-protocol between neighbors successfully guides a payload to a target. The embodied design makes the robots independent of explicit sensing of the payload or obstacles and alleviates the need for a steering mechanism; the distributed information-relaying-protocol makes the swarm independent of direct global-information or a central coordinating-element, facilitating transport even in the absence of a direct line-of-sight.  The approach is hierarchical: at the physical layer, cooperative transport spontaneously emerges but at a random direction; at the logical layer, a minimal communication protocol guides the transport to the target. Using physical robots we establish that transport is cooperative, and using numerical simulations we show that the decentralized protocol is scalable, optimal, and adaptive to a changing environment.

\end{abstract}

%%%%%%%%%%%% Make Title %%%%%%%%
\maketitle

Swarms in nature solve complex, integrated tasks --- ants transport objects through complex terrain~\cite{Dreyer2025}, birds murmur while evading predators~\cite{Papadopoulou2026}, fish shoal while seeking shelter~\cite{Berdahl2013}, and bacterial colonies flow collectively during quorum sensing~\cite{Bassler1999}.

Recent emergent technologies of artificial swarms show successful execution of collective archetypes, but usually only in isolated tasks: swarms cooperatively transport a payload (using occlusion-based sensing~\cite{Chen2015}, local communication~\cite{Alkilabi2017,Tuci2018,Pandit2026}, or direct mechanical interaction~\cite{Arbel2025}); a swarm can collectively navigate a maze (using global communications~\cite{Youssefi2021} or local density interactions~\cite{Sanchez2025}); flocking and schooling are achieved in aerial~\cite{Vasarhelyi2018}, marine~\cite{Berlinger2021}, and microscopic swarms~\cite{Bricard2013,Das2024} by combining local and global information; and microscopic swarms can effectively communicate through chemical sensing~\cite{Maass2016}. And while the behavioral repertoire of artificial swarms has been significantly expanded over the past decades, the challenge of designing swarms that can accomplish compound tasks remains largely open ended~\cite{Hamann2018}.

\begin{figure*}[t]
    \centering
    \includegraphics[width=1\linewidth]{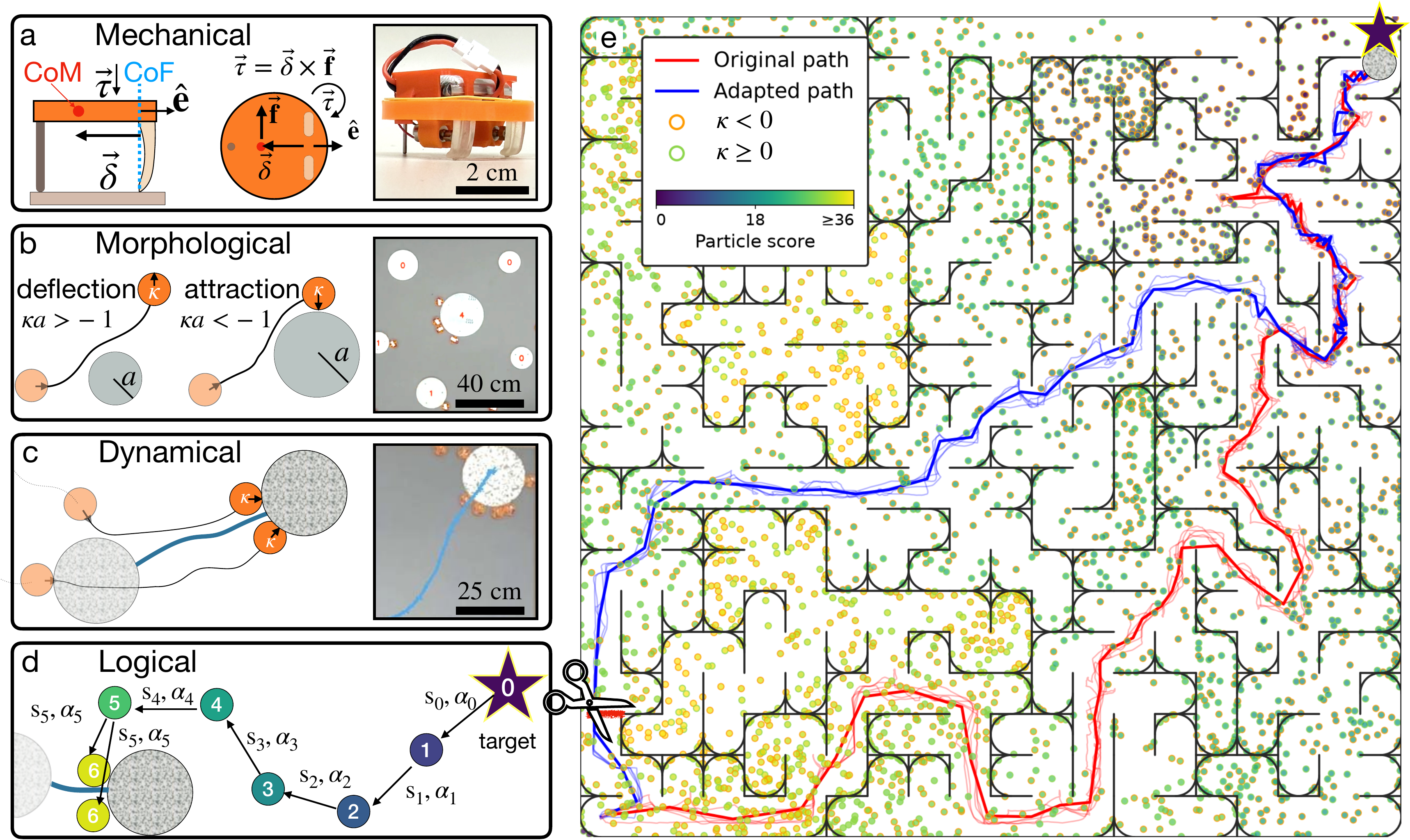}
    \caption{\footnotesize{\textbf{From embodied interactions to cooperative transport through a complex environment using a hierarchical swarm design}. (a) The Mechanical layer controls the response of an individual robot to an external force ($\vec{\mathbf f}$) whereby the offset ($\vec {\mathbf\delta}$) between the Center of Mass (CoM) and the Center of Friction (CoF), creates a torque ($\vec{\mathbf \tau}$), which rotates the robot’s heading ($\hat{\mathbf e}$). (b) The Morphological layer turns the mechanical response into an effective attraction to or repulsion from boundaries controlled by the  curvature ($1/a$) and curvity ($\kappa$). (c) The Dynamical layer  couples the push of an initiating robot to the cooperation of the recruited robot. (d) The Logical layer amplifies the cooperative transport in a direction dictated by the diffusion of score (s) throughout the swarm. (e) A distributed swarm using the hierarchy cooperatively transport a payload to target in a perfect maze where each agent uses only local information (blue path). When the maze is modified, the swarm adapts and finds the new shortest path (red path).}\label{fig01}}
    \vspace{-0.5cm}
\end{figure*}

In this work we present an artificial swarm that simultaneously accomplishes two tasks: cooperatively push a payload while solving a maze. The approach is hierarchical and combines physical computation at the individual level~\cite{Greven2025} that translates into cooperation at the swarm level, which is then guided through distributed information relaying. We show this approach successfully guide a payload to target in a complex (maze) environment (see Fig.~\ref{fig01} and Supporting Video S1).

The paper is arranged according to this hierarchy: (I) Description of the embodied properties in the robot that lead to payload pushing by the individual (Figs. ~\ref{fig02}a-c). There the robot tends to push a payload through mechanical response alone, with no explicit sensing; (II) Description of the emergent cooperative transport (Figs.~\ref{fig02}d-f and Supporting Video S2). Multiple robots synchronize and push in the same direction. This direction is emergent and chosen at random; (III) Controlling the transport direction by switching the mechanical response using a distributed algorithm. (Figs.~\ref{fig03} and ~\ref{fig04} and Supporting Video S3); and (IV) showing the solution is optimal (shortest path), scalable (linear increase with maze size), and adaptive (swarm finds newest shortest path when the maze is modified, Fig.~\ref{fig05}).

%%%%%%%%%%%%%% Figure1 - Graphical abstarct - physical layer (Individual-collective) and logical layer for achieving cooperative transport through maze %%%%%%%%%%%%%%%%%

\section{Effective description of mechanical interactions of individual robots}

We built a minimal experimental robotic platform that can be modeled using physically based effective equations of motion (EoM). These  EoM were recently shown to prevail in a range of natural and synthetic systems~\cite{Baconnier2025}. The ``robots'' in this model are deprived of explicit steering (sometimes called self-propelled particles), and instead re-orient according to external forces (or collisions) --- changes in their direction of motion is based on their innate mechanical response, which controls whether they turn away or into obstacles. This mechanical response can be controlled through a shift of the relative position of the robot's center of mass, offering controlled wall-response that does not require explicit sensing nor steering. 

\subsection{Individual robots}

\begin{figure*}[t]
    \centering
    \includegraphics[width=\linewidth]{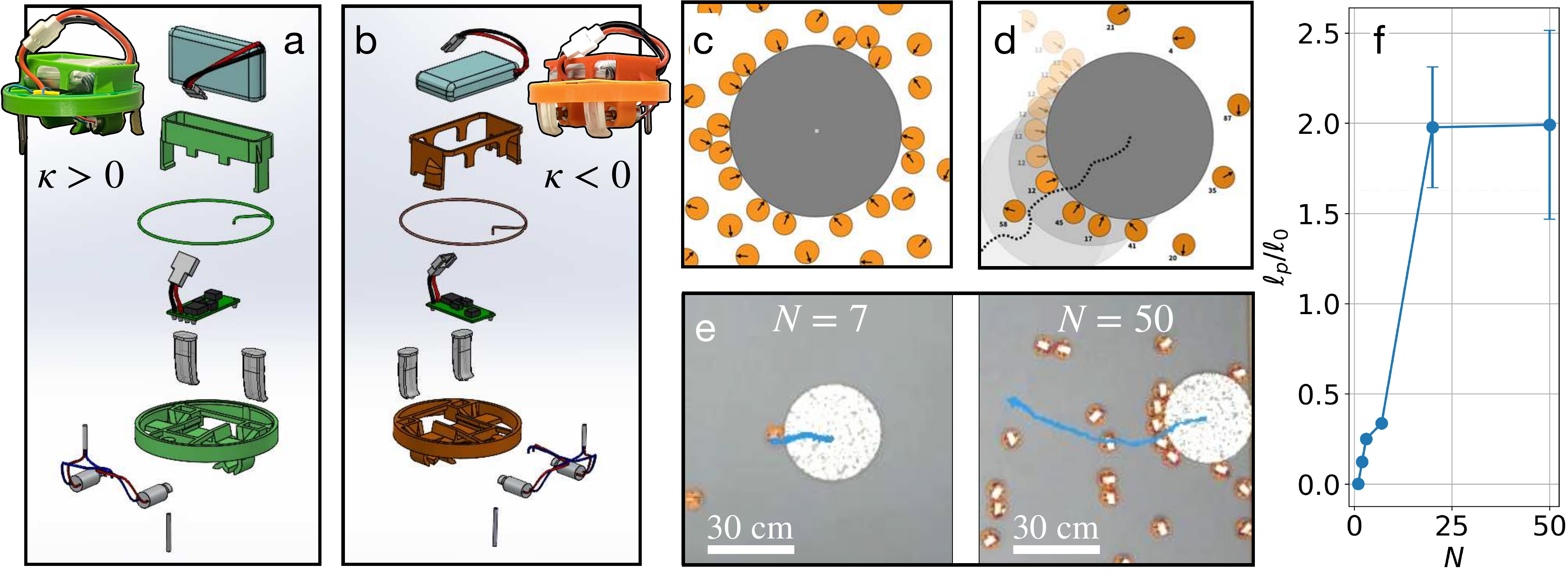}
    \caption{\footnotesize{{\bf From individual robot design to emergent cooperative transport.}  (a) Explosion view and photo of robots with positive ($\kappa > 0$) and (b) negative curvity ($\kappa < 0$) corresponding to turning away from obstacles or pushing into obstacles, respectively. (c) Illustration of robots individually attracted to a stationary circular obstacle (when Eq.~\ref{eqAttraction} is satisfied). (d) A moving circular obstacle effectively recruits robots to push in the direction of motion. (e) Illustrative trajectories of payload with two different swarm sizes ($N$). (f) Motion becomes faster and more persistent with increasing swarm size, surpassing size of bounding arena (dashed red line). }}
    \label{fig02}
    \vspace{-0.5cm}
\end{figure*}

We used a modified tripod design~\cite{Arbel2025} where robots are driven by two vibration motors mounted on a circular chassis ($2b = 5\;\rm{cm}$),  standing on two soft legs and one stiff leg (see Fig.~\ref{fig02}a, b adn Methods).

In the absence of obstacles or external forces, a robot moves at a nominal speed $v_0\approx 12\;\rm{cm/s}$ with an instantaneous velocity, $\vec{\mathbf{v}} \equiv \dot{\vec{\mathbf{r}}}$, predominantly along its heading direction, $\hat{\mathbf e}\equiv (\cos \theta,\sin \theta)$, (see Fig.~\ref{fig01}a). The heading is subjected to random noise, $\dot \theta = \sqrt{2v_0/\ell_0}\xi\left(t\right)$, which sets the typical  distance traversed in a straight line (the persistence length, $\ell_0$): over short segments ($\ll \ell_0$), the trajectory of an uninterrupted robot appears straight, but over longer segments ($\gg \ell_0$) the trajectory appears curved/random. $\xi$ is a stochastic term with zero mean and unit variance, $\langle \xi\rangle =0$, $\langle \xi ^2 \rangle = 1$. Robots move on the lab's floor, in a square arena of side $L=1.5\;\rm{m}$, and monitored by an overhead camera to extract their trajectories (see Methods). The robots' mean nominal-speed ($v_0$) and the persistence length ($\ell_0$) are then extracted from their trajectories by measuring the time dependent mean-square-displacement, $\langle \Delta r ^2 (t) \rangle$, where $ {\Delta \vec {\mathbf{ r}}}(t)\equiv \vec{\mathbf {r}} (t)- \vec {\mathbf{r}}(0)$, and identifying the transition from ballistic motion ($\langle \Delta r^2\rangle \propto t^2$, where $v_0 t \ll \ell_0$) to diffusive motion ($\langle \Delta r^2\rangle\propto t$, where $v_0t \gg \ell_0$)
~\cite{Howse2007}. The typical persistence length measured was $\ell_0 = 45 \pm 11 \rm{cm}$ (see SI).

When subjected to an external force, $\vec{f}$, robots are pushed along the force, and also rotate their heading in a direction that depends on the angle between the force and the heading. Recent work~\cite{Baconnier2025} found that a broad class of self-propelled particles that follow the above description is captured by
\begin{align}
    \vec{\mathbf{v}}(t) \equiv \frac{d}{dt}\vec{\mathbf r}(t) &= v_0 \hat{\mathbf e}(t) + \mu \vec{\mathbf f}(t),
    \label{eqForce}\\
    \frac{d}{dt} \hat{\mathbf e}(t) &= \kappa \hat{\mathbf e}(t) \times \left(\vec{\mathbf v}(t)\times\hat{\mathbf e}(t)\right) +\sqrt{2\frac{v_0}{\ell_0}}\xi(t)\hat{\mathbf e}_{\perp},
    \label{eqAlignment}
\end{align}
where $\mu$ is the robot's mobility which sets the proportionality of the force contribution to the velocity, and $\kappa$ is the robot's curvity, a mechanical quantity that sets the direction and the tightness of the robot's rotation when subjected to an external force (has units of curvature)~\cite{Arbel2025}. The dominant stochastic contribution is perpendicular to the heading's direction $\mathbf{\hat  e_\perp}$ (defined using the right-hand convention $\mathbf{\hat e}\times\mathbf{\hat e_\perp} = \mathbf{\hat z})$.

%%%%%%%%%%%%%% Figure 2 - Robot design and cooperativeness of transport %%%%%%%%%%%%%%%%%

The curvity, $\kappa$, is a key quantity in this work --- its sign and magnitude stem from the robot's internal structure and motion, and can be mechanically designed~\cite{Arbel2025}. For a small displacement of the center of mass ($\delta \ll b$) the curvity scales inversely with the displacement ($\kappa \propto 1/\delta$, see Fig.~\ref{fig01}a). The curvity can also be empirically measured: when subjected to a constant external force (e.g. $\vec{\mathbf{f}} = f_0 \hat{\mathbf{x}}$), Eqs.~\ref{eqForce},~\ref{eqAlignment} predict that the time evolution of the robot's orientation follows a simple overdamped pendulum equation: 
\begin{equation}
	\dot \theta = -\kappa f_0\mu \sin \theta .
		\label{eqPendulum}
\end{equation}
When the curvity is positive ($\kappa >0$), Eq.~\ref{eqPendulum} has a stable fixed point along the external force ($\theta^* = 0$) and the robot eventually aligns and moves along the direction of the external force. More interestingly, when the curvity is negative ($\kappa <0$), Eq.~\ref{eqPendulum} has a stable fixed point in the opposite direction ($\theta^* = \pi$), and the robot turns against the external force~\cite{BenZion2023}. If the robot's self-propulsion speed overcomes  the external force ($v_0>\mu f_0$), the robot will head and move against the external force. The curvity measured using the model in Eq.~\ref{eqPendulum} was $\kappa = 0.22\pm0.02/b$ and $\kappa = -0.19\pm 0.07/b$ for aligning and pushing robots respectively (expressed in units of the robot's radius, $b$). This force alignment is a crucial ingredient in the physical intelligence presented here: its balance allows a robot to push a payload or avoid a wall without having to explicitly sense them.

\subsection{Mechanical attraction through morphology}

When the robot interacts (collides) with a curved boundary of radius $a$ (wall/payload/another robot), the force by the boundary also induces alignment, which can turn the robot towards ($\kappa<0$) or away from ($\kappa >0$) the boundary. When the alignment ($\kappa$) and curvature ($1/a$) satisfy the inequality 
\begin{equation}
	\kappa + 1/a <0,
		\label{eqAttraction}
\end{equation}
the robot will be  mechanically attracted to the boundary (see illustration in Fig.~\ref{fig02}c). The condition for this effective attraction was recently derived~\cite{Arbel2025,Casiulis2025} as a subcritical pitchfork bifurcation in the dynamical equations~\cite{Strogatz2018} that stem from the effective equations of motion in Eqs.~\ref{eqForce},\ref{eqAlignment}. 

Instead of an explicit steering-sensing-logic mechanism, robots are attracted to the payload through physical computation, based on a mechanical bifurcation.

\section{Cooperativeness of transport}

The condition set by the inequality in Eq.~\ref{eqAttraction} applies to stationary boundaries, but can be also extended to a moving wall (i.e. payload)~\cite{Arbel2025}. When a circular obstacle is moving at a speed ($u$) sufficiently slower than the robot's speed ($u \ll v_o$), the condition holds up to corrections of order $\mathcal{O}(u/v_0)$. An important consequence of the motion is generating a recruiting effect, where robots join to push in the same direction: given a robot initiating the pushing of a payload in some direction ($\hat{\mathbf{x}}$, w.l.o.g), a following robot now interacts with a boundary that is moving with a velocity $u\hat{\mathbf{x}}$. The interaction of a subsequent robot with the moving boundary is no longer isotropic (as in Fig.~\ref{fig02}c) --- not all points along the perimeter are equal: the leading and trailing ends form isolated fixed points, with only the aft being stable (see Fig.~\ref{fig02}d). This is the precursor for the cooperativeness of the transport --- robots are recruited to the payload's aft, thereby push in a common direction. 

We tested the transport efficiency with physical robots by measuring the persistence length of the payload with growing swarm size ($N$). To satisfy Eq.~\ref{eqAttraction} we used a circular payload of radius $a=15\;\rm{cm} = 6b$ ($\kappa a \approx -1.2<-1$), and a range of swarm sizes ($N=[1,50]$). The payload's measured persistence length surpassed the mean persistence length of the individual robots ($\ell_p =90\;\rm{cm}>\ell_0$),
showed super-linear increase with swarm size (pointing at cooperative dynamics~\cite{Hamann2018}),  and was effectively limited by the size of the experimental arena ($\ell_p>L/2=75\;\rm{cm}$, see Figs.~\ref{fig02}e-f). The cooperativeness of the transport was previously predicted numerically~\cite{Arbel2025}  and the experimental verification  supports that the effective model survives the reality gap.

The emergent cooperative transport above offers a powerful ingredient for a synergetic swarm, however, for a swarm to successfully navigate a payload in a complex environment it has to address two issues: (\textit{i}) {\bf Guided motion} --- Since the motion of the payload is emergent, its direction is effectively chosen at random, as it originates from a spontaneous symmetry breaking that is sensitive to an initial configuration. Merely pushing the payload is not enough and the swarm needs  a mechanism to guide the direction of the transport;  (\textit{ii}) {\bf Wall interactions} --- Transporting a payload in a complex maze imposes two seemingly contradictory requirements: robots need to push the payload but not the walls. Typically this is solved by adding sensing and steering to each robot so it will change direction when encountering a wall or continue to push when coming across the payload~\cite{Chen2015,Alkilabi2017,Tuci2018,Pandit2026}. But without steering, and at a fixed curvity, a robot will tend to be more attracted to a flat wall ($1/a\rightarrow 0$) than to a convex payload ($1/a>0$, see Eq.~\ref{eqAttraction}). Below we show that robots that can change their own curvity  can solve both \textit{i} \& \textit{ii} without resorting to explicit wall sensing nor steering.

%%%%%%%%%%%%%% Figure 3 - Occlusion based transport %%%%%%%%%%%%%%%%%

\begin{figure}[t]
    \centering
    \includegraphics[width=\linewidth]{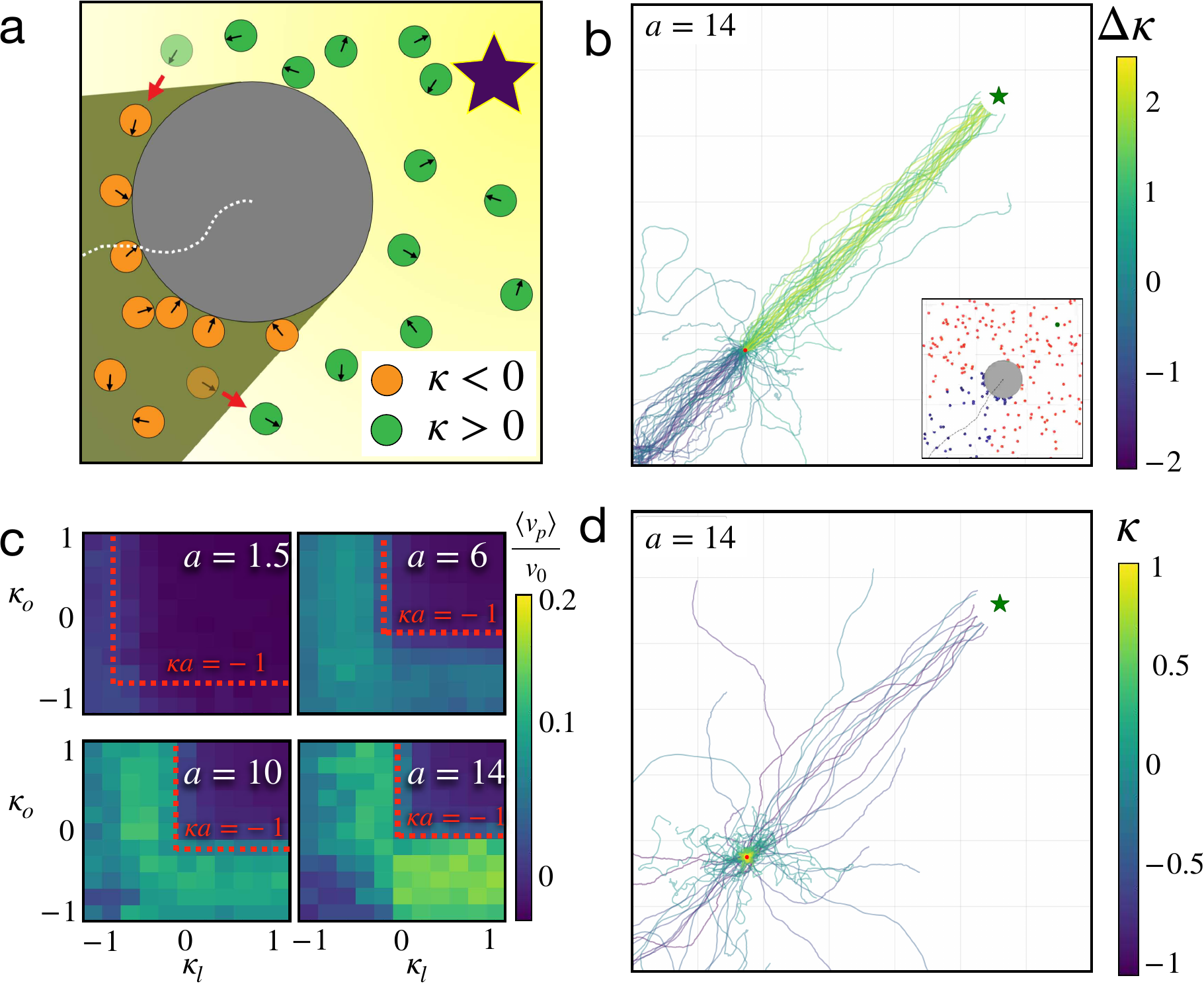}
    \caption{\footnotesize{\textbf{Guiding transport through curvity differences} (a) Illustration of the occlusion-based curvity switching ---  robots dynamically switch their curvity from positive (green) to negative (orange) when entering occluded region. (b) Payload is pushed along positive curvity differences ($\Delta \kappa \equiv \kappa_l - \kappa_o$) towards the target (inset shows an illustrative trajectory). (c) Mean payload speed ($v_p$) for different combinations of occluded ($\kappa_o$) vs. line-of-sight ($\kappa_l$) curvities shows amplification in payload speed when  inequality Eq.~\ref{eqAttraction} is satisfied. (d) Speed switching (varying $v_0$) shows inconsistent transport when  Eq.~\ref{eqAttraction} is satisfied.}}
    \label{fig03}
    \vspace{-0.5cm}
\end{figure}
\section{Guiding transport through curvity gradients}
Self-propelled robots with negative curvity ($\kappa < 0$) are effective in pushing a payload; consequently they tend to get stuck on walls/corners. Conversely, robots with positive curvity ($\kappa >0$) slide, and deflect from walls, but are ineffective in pushing a payload (see Fig.~\ref{fig01}b). By mitigating between the two states, robots can guide the payload in the presence of obstacles/walls.  This approach does not require the robot to continually measure its surrounding and ``decide'' to push or to avoid the payload. Instead, the robot's internal mechanical state sets the desired response. This is best illustrated by changing the curvity field around a payload to create an effective pressure difference that moves the payload in the direction of higher curvity. 

We first show that an externally imposed curvity difference directs the motion of the payload (see Fig.~\ref{fig03}a). We then show that even in the absence of the global information offered by an externally imposed field, individual robots can exclusively use local information to collectively guide the payload to the target.

\subsection{Directed transport using global information}
Inspired by previous work on occlusion based transport~\cite{Chen2015}, we impose a global curvity field based on whether the payload occludes the line-of-sight to the target. As the target-facing side of the payload is interacting with robots with a different curvity than its opposite side, the payload experience a net force along the line to the target  (see illustration in Fig.~\ref{fig03}a and SI).

Using a numerical simulation engine, we tested a curvity mitigation protocol on a swarm of self-propelled particles that follow the effective equations of motion in Eqs.~\ref{eqForce}\&~\ref{eqAlignment}, where the force on particle $i$, is the sum of forces subjected by all other self-propelled particles and the passive particle (payload).

Each simulation is initialized with the payload at a fixed distance from the target, with randomized particles' positions and orientations while using periodic boundary conditions. A particle's curvity is then set based on the target's occlusion: if a particle has a direct line of sight, the curvity is set to $\kappa_l$, if the particle is occluded, its curvity is set to $\kappa_o$
\begin{equation}
	\kappa_i \leftarrow 
    \begin{cases}
    \kappa_l  & \text{line of sight} \\
    \kappa_o  & \text{occluded}.
\end{cases}
		\label{eqOcclusion}
\end{equation}
 When the difference between line-of-sight to occluded curvities is positive ($\Delta \kappa \equiv \kappa_l-\kappa_o>0$), the particles with the lower curvity accumulate on the payload's side opposite to the target leading to directed motion (see Figs.~\ref{fig03}a,b, SI, and Supporting Video S3).   

Testing different curvity combinations ($\kappa_l$ and $\kappa_o$ between $[-1,1]$) and payload sizes ($a$ between $[1.5,14]$) shows that transport is strongly oriented along the curvity difference (from negative to positive). We find that oriented transport depends on the curvity difference, and works even if both $\kappa_o$ and $\kappa_l$ are positive. However, the directed transport is substantially amplified once the attraction criterion is satisfied  (Eq.~\ref{eqAttraction}, see Fig.~\ref{fig03}b,c). We also tested the previously proposed approach where robots mitigate their random walk based on occlusion~\cite{Chen2015}. We found that switching the robot's nominal speed ($v_0$) at a fixed curvity can also guide the payload, yet not as consistently as using curvity gradients (see Fig.~\ref{fig03}d). Speed switching showed inconsistent transport even when criteria Eq.~\ref{eqAttraction} was satisfied. At positive or vanishing curvity ($\kappa =0$) known in the literature as Active Brownian Particles (ABP)~\cite{Howse2007}, no transport is observed, even when occluded particles push harder.

\subsection{Directed transport using local information}

Finally, we show that the swarm can guide a payload to the target even without a direct line-of-site, by proposing an information relying scheme where individuals diffuse score information~\cite{Slavkov2018,Mirhosseini2022, BenZion2023} relative to the target.

\begin{figure}[t]
    \centering
    \includegraphics[width=\linewidth]{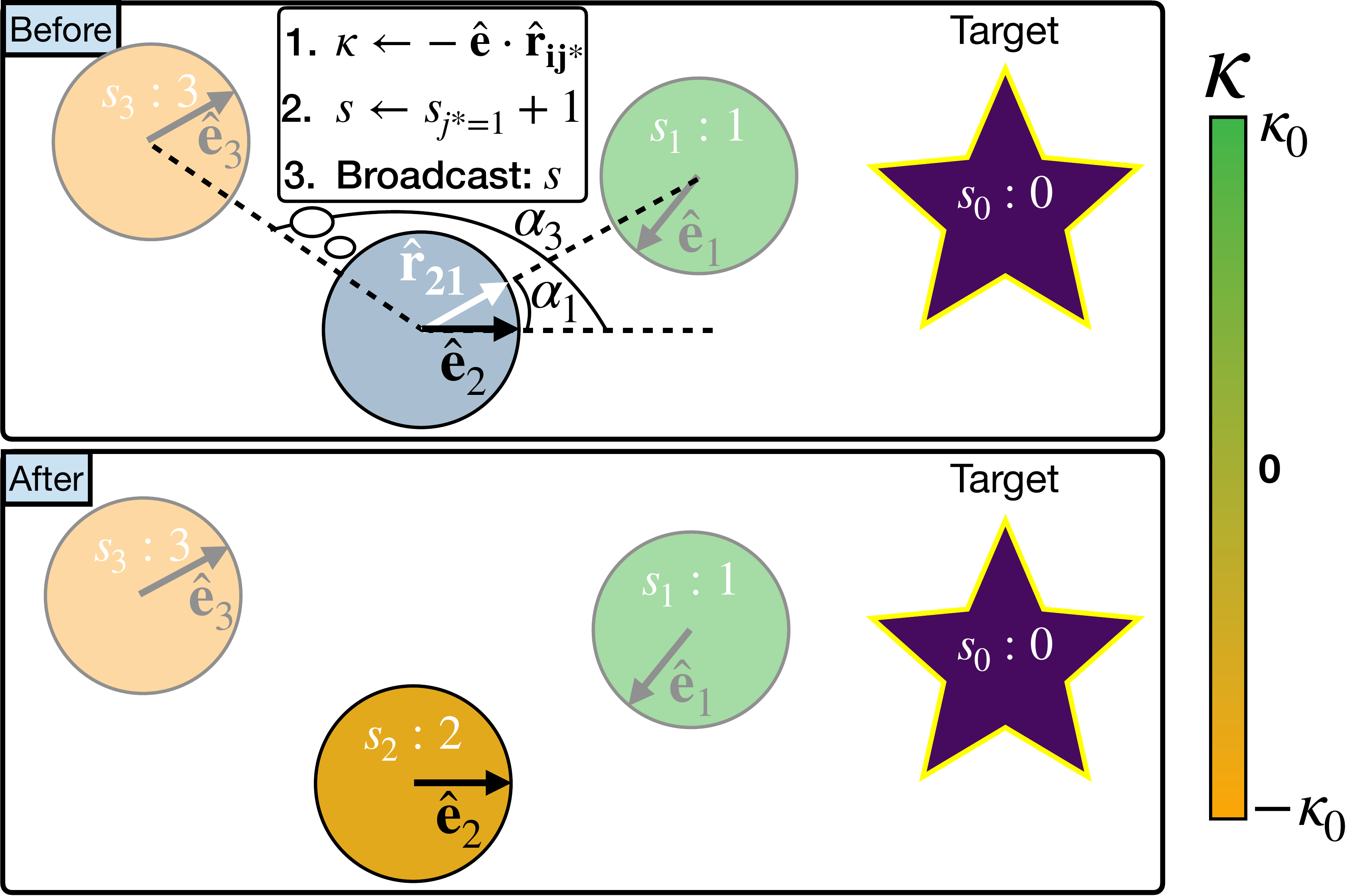}
    \caption{\footnotesize{\textbf{Information relay and curvity update}. A robot (middle) changes its own curvity based on its heading's component relative to the lowest score neighbor ($\alpha_1$), and broadcast a score +1 (see Eq.~\ref{eqCurvityUpdate} and Alg.~\ref{alg:comm}).}}
    \label{fig04}
    \vspace{-0.5cm}
\end{figure}

The relaying scheme is defined by two components executed independently by each robot: (i) the robot broadcasts an integer score $s$, and (ii) the robot updates its curvity depending on the relative position of the lowest-score-neighbor (see illustration in Fig.~\ref{fig04}). Communication is local and does not permeate walls. 

After receiving score values from its neighbors $\{s_j\}$, a robot sets its own score to the minimum received score plus one: $s\leftarrow s_{j^*}+1$ (the target emits a score of zero). This makes a robot's score a proxy for its discrete hop-count distance to the target, which unlike recent work~\cite{Youssefi2021} is decoupled from the Euclidean distance to the target. This way only robots close to the target need to sense it directly, eliminating the need for a direct line-of-sight of the payload. Robot $i$ then changes its curvity based on the direction to the lowest-score-neighbor by setting
\begin{equation}
    \kappa_i \leftarrow -\kappa_0\;\mathbf{\hat e_i}\cdot\mathbf{\hat r_{ij^*}},   
\label{eqCurvityUpdate}
\end{equation}
where $\mathbf{\hat r}_{ij^*}$ is the center-to-center unit vector connecting the the $j^*$th neighbor, and $\kappa_0$ is the robot's curvity scale (here set to 1). In the robot's frame it can be expressed as $\mathbf{\hat r}_{ij^*} = \cos \alpha_{ij^*} \mathbf{\hat e} + \sin\alpha_{ij^*} \mathbf{\hat e}_\perp$ (where $\alpha_{ij^*}$ is the angle between the center-to-center and the robot's heading, see Fig.~\ref{fig04}). The rule in Eq.~\ref{eqCurvityUpdate} can also be written as $\kappa \leftarrow -\kappa_0\cos \alpha_{ij^*}$ to express that the robot needs to know only the angle relative to its neighbor, and does not require information about its absolute heading ($\theta$) relative to some global frame of reference. The update rule in Eq.~\ref{eqCurvityUpdate} results in a robot changing to negative curvity (pushing) when heading in the direction of the target, and positive curvity (deflecting) when the target is behind it. If the payload is found in the robot's path, it will be pushed towards the target. If the robot is not interacting with anything, the change of curvity would not affect its motion. The recruitment effect (Fig.~\ref{fig02}) amplifies the pushing as the swarm transports the payload to the target. The embedded pseudo-algorithm is described in Alg.~\ref{alg:comm}. 

%%%%%%%%%%%%%% Figure 4 - Communication protocol %%%%%%%%%%%%%%%%%

\section{Scalability and optimality of cooperative transport in a maze}
To test robustness of the combined decision making (Alg.~\ref{alg:comm}) with mechanics (Eqs.~\ref{eqForce}\&~\ref{eqAlignment}) we numerically simulated swarms in a maze environment with a target and a payload. Mazes were generated using Wilson's algorithm~\cite{Wilson1996}, where every two cells are connected by a single path (perfect mazes), and wall interaction is modeled similarly to particle interaction (soft-core repulsion, see SI). This creates a particularly challenging setting for the swarm as there is only one trajectory from entry to exist, with the rest leading to dead-ends. 

The results of the numerical simulations show that the payload is robustly transported to the target. This was verified over a range of conditions including variable payload size, curvity values, communication ranges, and discretized orientations and cruvities (see SI), suggesting suitability with existing swarm platforms~\cite{Erol2007}.  We next characterize the scalability, optimality, and adaptability of the approach.

\subsection{Scalability}
\begin{figure*}[t]
    \centering
    \includegraphics[width=\linewidth]{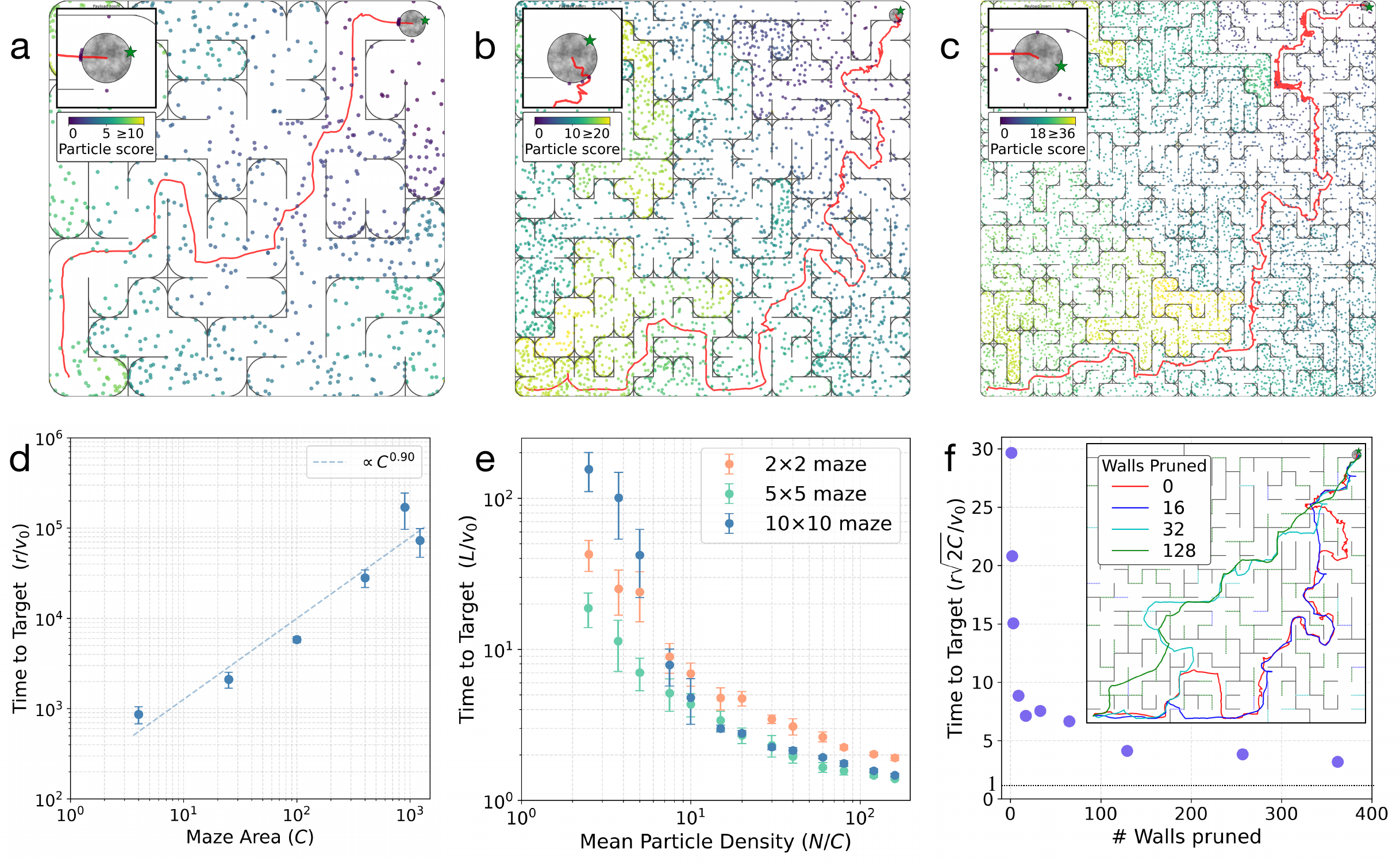}
    \caption{\footnotesize{\textbf{Scalability, optimality, and adaptability}. (a-c) The swarm transports the payload to the target with increasing maze size, $C$, at a constant mean swarm density ($N/C=10$). (d) The time to target (normalized to the time a robot traverses a single cell $r/v_0$) scales sub-linearly with maze size. (e) The payload is transported to target in a sparse swarm ($N/C<3$) and time to target (normalized to the size, $L$), decreases with increasing swarm density. (f) The swarm adapts to maze changes (wall pruning) and finds the new optimal path to target. The time to target (normalized to maze diagonal) decreases when shorter paths are introduced).
    }}
    \label{fig05}
    \vspace{-0.5cm}
\end{figure*}

    We tested the transport characteristics in variable configurations of maze and swarm sizes (number of cells $C\in[4,\;1225]$ and number of bots $N\in [40,\;15,000]$, see Fig.~\ref{fig05}). We find the approach to be robust, and that the swarm consistently transports the payload to the target. Time to target scales linearly with maze size $t^*\propto C$ (Fig.~\ref{fig05}a-d). Below $N/C =10$, the time to target substantially increases, yet even in a sparse swarm with fewer than 3 robots per cell (on average) the payload ultimately makes it to the target (Fig.~\ref{fig05}e).

%%%%%%%%%%%%%% Algorithm 1 - Curvity update and information relay %%%%%%%%%%%%%%%%%
%\begin{figure}[t]

\begin{algorithm}[t]
    \SetKwInput{KwGiven}{Given}
    \SetKwInput{KwUpdated}{Update}

    \label{alg:comm}

    \KwUpdated{Own score $s$ and curvity $\kappa$}

    \BlankLine

    Receives neighbors' scores $\{s_j\}$ and relative positions $\{\alpha_j\}$\;

    \BlankLine
    \uIf{message received}{
        $j^* \leftarrow \arg\min_j s_j$\;

        $s \leftarrow s_{j^*}+1$\;
        $\kappa \leftarrow -\hat{\mathbf{e}}\cdot \mathbf{\hat{r}_{ij^*}}$\;
    }

    \BlankLine

    Broadcast $s$\;

    \BlankLine
    \caption{Curvity and score update}
\end{algorithm}

\subsection{Optimality and adaptability}
    Wilson's algorithm~\cite{Wilson1996} used for generating the mazes, creates perfect-mazes with only one path to target. To test the ability of the swarm to choose the shortest path, we manually pruned walls from the perfect maze, and measured the time to target (see Figs.~\ref{fig01}e). We find that the swarm adapts and picks the shorter path once such appears. Testing further wall-pruning (randomly chosen) shows that the time to target consistently decrease with the availability of shorter paths (Fig.~\ref{fig05}f). This demonstrates that the swarm can adapt to a changing maze and find the shortest path to target.

\subsection{Sensitivity to swarm initialization}
    Lastly, we tested the approach when the swarm begins localized near the payload, with none of the robots initially in sight of the target (see Supporting Video S4). In the examples so far the swarms was initialized distributed throughout the maze, so from the  very beginning there was at least one robot in sight of the target that could then relay the information through the swarm. To test the ability of the swarm to first find the target and then transport the payload we initialized the swarm near the payload, all with identical scores and positive curvities (obstacle avoiding). In the initial phase, the positive curvity robots slide along the walls of the maze and spread out. Once one of the robots becomes informed of the target, scores are quickly relayed, and the swarm enters a second phase where it transport the payload to the target.

 %%%%%%%%%%%%%% Figure 5 - Scalability  Optimality and Adaptability %%%%%%%%%%%%%%%%%

\section{Discussion and conclusions}

In our work we presented a control hierarchy for robotic swarms to achieve a compound-task --- cooperatively transporting a payload to target while navigating a complex maze environment. The hierarchy builds on the physical foundation of the individual robot where payload pushing stems from the very mechanical design of the individual robot. This form of physical-intelligence offloads decision making to Newton's laws of motion. This layer is then leveraged at the collective level where the non-linear equations of motion of a moving payload has a recruiting effect which amplifies the pushing of the individual. A minimal logical layer builds on the physical layer by mitigating the mechanical response of the individual and guides the emergent cooperation to the target. It uses an intra-swarm conditional diffusion protocol to relay information using only local communication, without explicit sensing nor global information.

Experiments with robots support the robustness of the mechanical model, and numerical simulations based on the model support that with a minimal logical-layer, a distributed swarm cooperatively transports a payload to target in a complex maze. The emergent physical-intelligence is robust over a range of settings, scalable with maze size, adaptable to a changing maze, optimal in finding the shortest path, and works whether the swarm starts spread throughout the maze or initially localized near the payload.

Traditional maze-solving algorithm such as Depth-First Search (DFS)~\cite{Lucas1882}, Breadth-First Search (BFS)~\cite{Moore1959}, $A^*$~\cite{Dechter1985}, or others~\cite{Alamri2021} can achieve some of the above features but with requirements incommensurate with a swarm --- the algorithms typically require global information of the maze (graph) or embedded memory that scales with the maze size (along with appropriate odometry/sensing/steering). This means an individual in a swarm that can solve a small maze may run out of memory before being able to solve a larger maze. Moreover, the time to exit in these algorithms typically increases with number of possible routes~\cite{Alamri2021}, whereas the combined physical-intelligence approach presented here shows a speed-up with increasing maze connectivity (pruning).

The approach presented here requires the swarm to populate  the path between the payload and the target (even sparsely), similar to foraging ants~\cite{Feinerman2018}. This makes the current solution particularly appealing in scenarios where the cost of a meandering payload is much greater than moving a robot (i.e. individuals are fast, cheap, and out of control~\cite{Brooks1989a}). This can find applications ranging from autonomous underground mining~\cite{Azpurua2023,Du2025} to cooperative drug-delivery~\cite{Kim2025}. A range of recent experimental platform could facilitate the curvity mitigation mechanism (Eq.~\ref{eqCurvityUpdate}): from macroscopic mechanical robots~\cite{Arbel2025,Mohanti2026} to millimeter maze-solving droplets~\cite{Maass2016,Mukhopadhyay2026}, through self-chemotactic immune cells~\cite{Insall2022} to artificial microswimmers~\cite{BenZion2020,BenZion2022,Das2024}, with potential applications in medicine and industry.

\begin{small}
	\section*{Methods}
		\subsection*{Robot design}
		    Robots consist of a pair of counter rotating 	vibration motors (DC Mini Vibration Motor 14000 RPM), tight-fit to a 3D printed circular chassis (Prusa) of diameter $2b = 5\;\rm{cm}$, standing on two soft 3D printed legs (Formlabs, Elastic50A Resin) and one stiff leg (2 mm steel rod). Robots are powered by a lithium ion battery (3.7V 260 mAh LiPo Battery), connected to a radio antenna that allows remote simultaneous on/off control (Qiachip 433 MHz RF Receiver, see Fig.~\ref{fig02}a, b and SI). 

		\subsection*{Data acquisition}
			Experiment with payload and robots were performed on the lab floor (linoleum) and recorded using an overhead camera (Elgato Facecam Pro 4K60). Payload and robots are located using a python implementation of CV2~\cite{Bradski2000} (using circular Hough transform~\cite{Hough1962}), and  motion in the x-y plane is linked using trackPy~\cite{Allan2014} and analyzed using custom scripts to extract locations $\vec{\mathbf{r}}\left(t\right)$. 

		\subsection*{Data and code availability}
            Results and source code are available online.

        \section*{Acknowledgment}
            We acknowledge discussion with N. Oppenheimer, and the support of the Dutch Brain Interface Initiative, Project No. 024.005.022 of the research programme Gravitation financed by the Dutch Research Council (Nederlandse Organisatie voor Wetenschappelijk Onderzoek).
	
    \section*{Supporting materials}
	\begin{enumerate}[nosep]
    	\item Supplementary information
	    \item Code base is found online
	    \item Robot design files
    	\item Supporting Videos
	    \begin{itemize}[nosep,leftmargin=3pt]
    	    \item S1 --- A swarm cooperatively transport a payload to target in a maze     
	        \item S2 --- A swarm cooperatively transports a circular payload 
        	\item S3 --- Directed transport using occlusion based curvity gradient
			\item S4 --- A swarm finds the target and cooperatively transports a payload
	    \end{itemize}
	\end{enumerate}
\end{small}

    \bibliography{aMazingSwarm}

\end{document}